\pdfoutput=1
\documentclass[letterpaper,10pt,journal,twoside]{IEEEtran}

\usepackage{amsmath}
\usepackage{amssymb}
\usepackage{booktabs}
\usepackage{float}
\usepackage{graphicx}

\usepackage{enumitem}
\PassOptionsToPackage{table}{xcolor}
\usepackage{tikz}
\usetikzlibrary{arrows.meta,positioning,calc}
\usepackage{cite}
\usepackage{url}
\usepackage{multirow}
\usepackage{array}
\usepackage{microtype}
\usepackage[colorlinks=true,linkcolor=blue!55!black,citecolor=blue!55!black,urlcolor=blue!55!black]{hyperref}

\definecolor{ourshl}{gray}{0.92}

\title{
MemoryDP: Memory-Augmented Causal Diffusion Policy for State-Ambiguous Manipulation
}

\newcommand{\paperKeywords}{Imitation learning, learning from demonstration.}
\newcommand{\finalMonthYear}{November, 2026}
\author{Zhiwei~Yang, Qingda~Hu, Ke~Wu, Ziheng~Qiu, Shanshuai~Yuan, Jieru~Zhao, and Wenchao~Ding%
\thanks{Manuscript received Aug. 5, 2026; revised Nov. 5, 2026; accepted Nov. 25, 2026. Editor Wei Pan recommended publication after review by the Associate Editor and reviewers. Support came in part from the National Natural Science Foundation of China (Grant 62403142) and the Science and Technology Commission of Shanghai Municipality (Grant 24511103100). (Corresponding author: Wenchao Ding.)}%
\thanks{Zhiwei Yang, Qingda Hu, Ke Wu, Ziheng Qiu, Shanshuai Yuan, and Wenchao Ding are with Fudan University, Shanghai 200433, China (e-mail: dingwenchao@fudan.edu.cn). Zhiwei Yang is also with Shanghai Innovation Institute, Shanghai 200231, China. Zhiwei Yang, Qingda Hu, Ke Wu, Shanshuai Yuan, and Wenchao Ding are with TARS Robotics, Shanghai 201100, China.}%
\thanks{Jieru Zhao is with Shanghai Jiao Tong University, Shanghai 200240, China.}}
\newcommand{\mem}{\mathcal{M}}
\newcommand{\R}{\mathbb{R}}
\newcommand{\traj}{\mathbf{A}}
\newcommand{\cond}{\mathbf{c}}
\newcommand{\query}{q}
\newcommand{\retr}{r}
\newcommand{\enc}{f_\phi}
\newcommand{\denoise}{D_\theta}
\newcommand{\longenc}{g_\psi}
\newcommand{\loss}{\mathcal{L}}
\newcommand{\mask}{\Gamma}
\newcommand{\E}{\mathbb{E}}
\newcommand{\MHA}{\operatorname{MHA}}
\newcommand{\LN}{\operatorname{LN}}
\newcommand{\Cos}{\operatorname{cos}}

\newcommand{\figMemoryDPOverview}{%
\begin{figure*}[t]
    \centering
    \includegraphics[width=\textwidth]{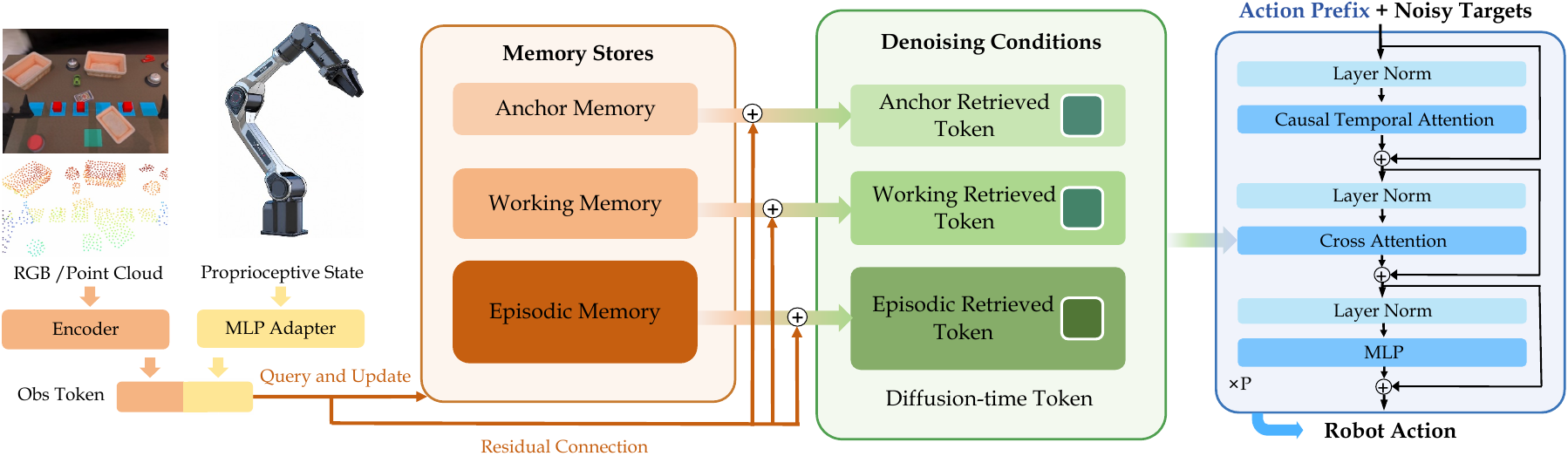}
    \caption{MemoryDP policy architecture. RGB images (MemoryDP) or point clouds
    (MemoryDP3) are encoded with proprioception into an observation token that
    independently queries the pre-update anchor, working, and episodic stores. The three
    retrieved tokens and a diffusion-time token condition causal denoising under a rolling
    historical-action prefix; the observation token is then written back to memory.}
    \label{fig:memorydp_overview}
\end{figure*}
}

\newcommand{\figStateAmbiguity}{%
\begin{figure*}[t]
    \centering
    \includegraphics[width=\textwidth]{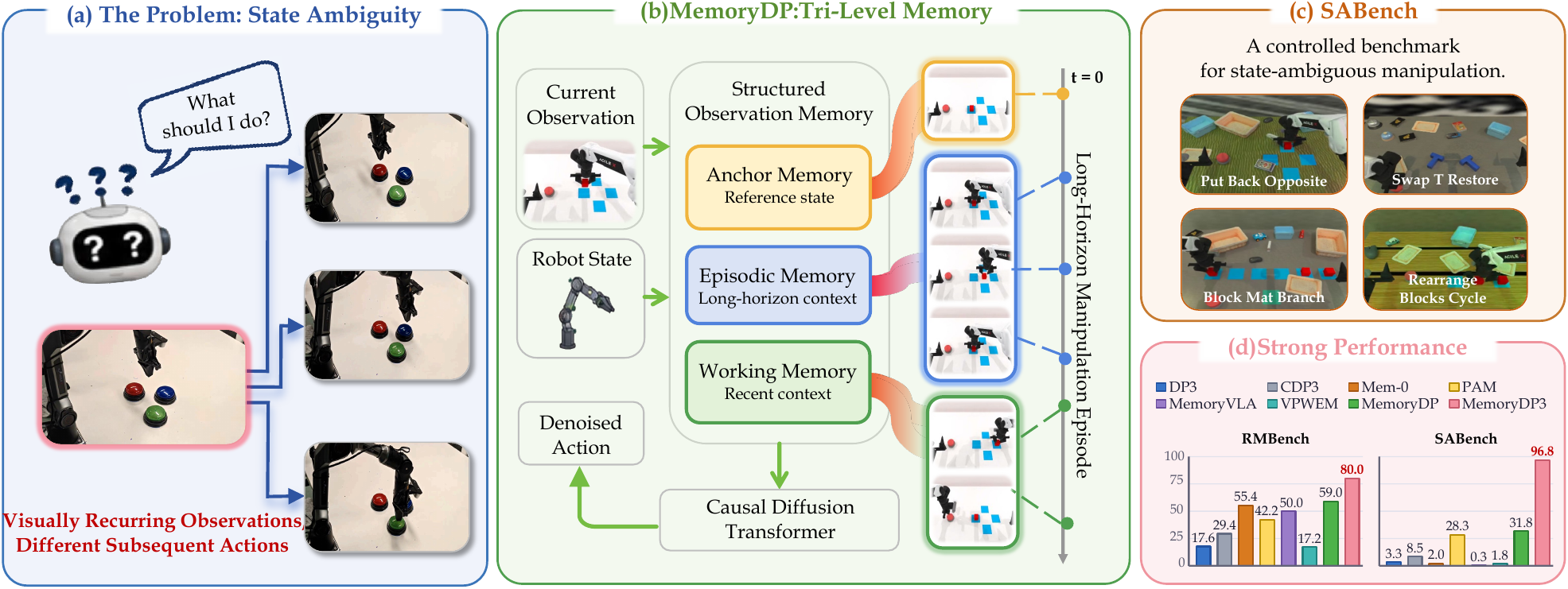}
    \caption{Overview of MemoryDP for state-ambiguous manipulation. (a) Visually recurring observations appear across task phases while requiring different subsequent actions. (b) MemoryDP organizes structured memory into anchor, working, and episodic stores for the episode reference state, recent context, and long-horizon evidence. (c) SABench evaluates memory-dependent action selection across four controlled tasks.
    (d) MemoryDP3 achieves the highest observed average success rates among representative methods,
    reaching 80.0\% on RMBench and 96.8\% on SABench.}
    \label{fig:state_ambiguity}
\end{figure*}
}

\newcommand{\figSABenchTaskOverview}{%
\begin{figure*}[t]
    \centering
    \includegraphics[width=\textwidth]{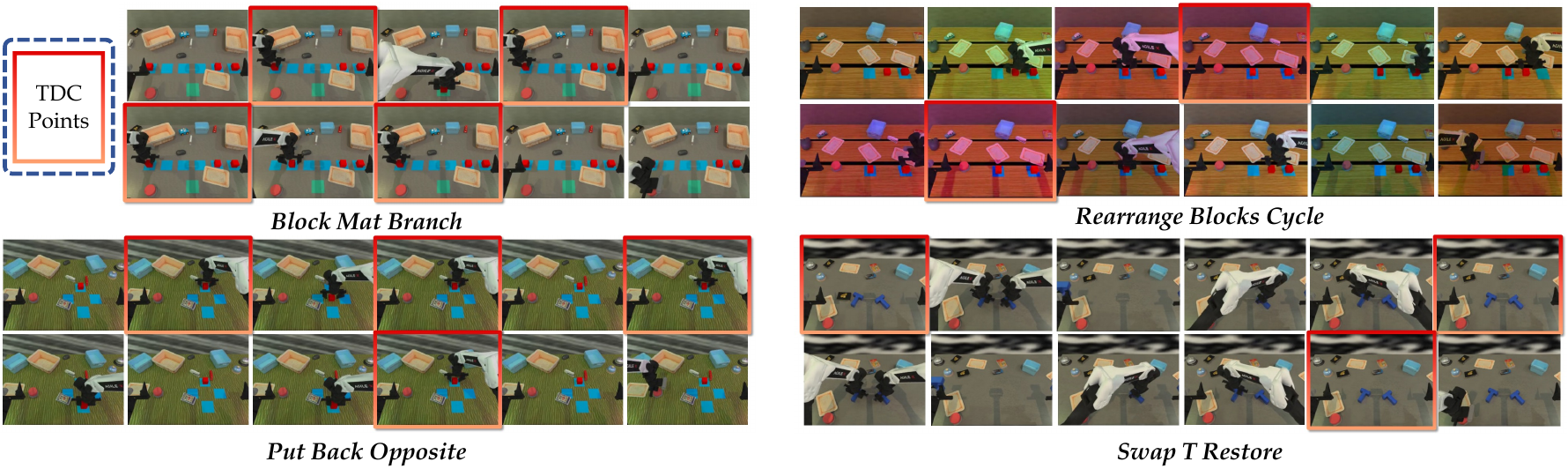}
    \caption{SABench task overview. Each task contains recurring observations whose correct
    subsequent actions depend on history. Red boxes mark all occurrences in the largest
    recurring ambiguity set, and their count defines the task's TDC value.}
    \label{fig:sabench_task_overview}
\end{figure*}
}

\newcommand{\figMemoryRetrievalTrace}{%
\begin{figure*}[t]
    \centering
    \includegraphics[width=\textwidth]{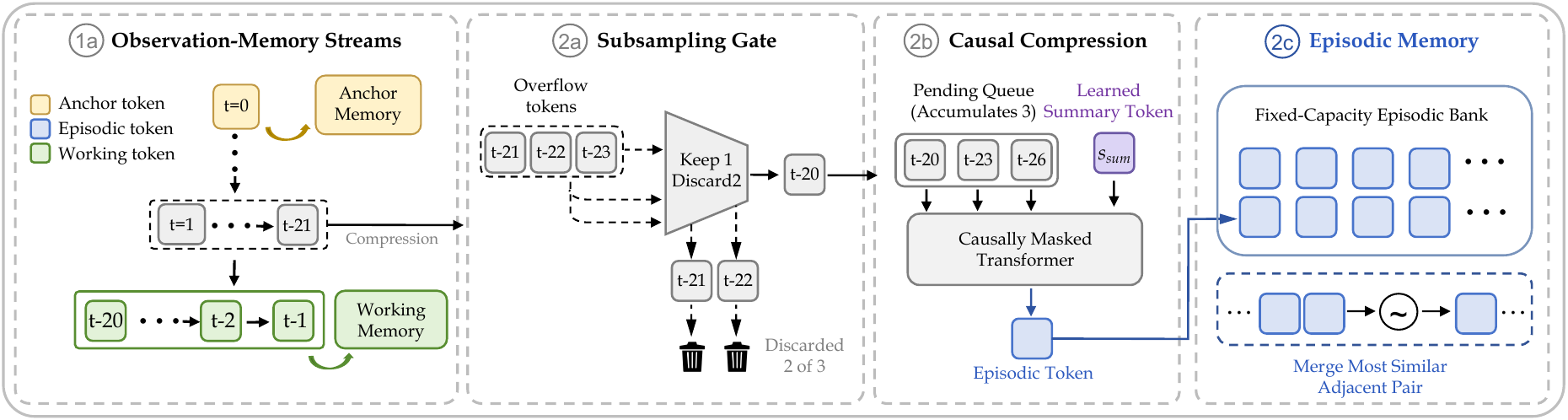}
    \caption{Structured memory organization and update. (1a) Anchor memory stores the
    episode reference token; working memory keeps an uncompressed FIFO window of recent
    tokens. At step $t$, $q_t$ queries the pre-update stores and is written afterward.
    Tokens leaving the working window pass (2a) interval-based admission and (2b) causal
    compression with a learned summary token into (2c) a fixed-capacity episodic bank,
    where the most similar adjacent pair is mean-merged when an append exceeds capacity.}
    \label{fig:memory_mechanism}
\end{figure*}
}

\newcommand{\tabCompletedFiveResults}{%
\begin{table*}[t]
    \centering
    \caption{Simulation success rates (\%) on RMBench~\cite{rmbench} and SABench.
    SABench uses the clean configuration unless marked (r), which denotes the
    randomized configuration. Dashes indicate inapplicable entries.}
    \label{tab:main_results}
    \footnotesize
    \setlength{\tabcolsep}{3pt}
    \begin{tabular*}{\textwidth}{@{}l@{\extracolsep{\fill}}cccccc@{\hskip 8pt}ccccc@{}}
    \toprule
    & \multicolumn{6}{c}{RMBench~\cite{rmbench}} & \multicolumn{5}{c}{SABench} \\
    \cmidrule(lr){2-7}\cmidrule(lr){8-12}
    \textbf{Method} &
    \shortstack[c]{Observe And\\Pick Up} &
    \shortstack[c]{Put Back\\Block} &
    \shortstack[c]{Rearrange\\Blocks} &
    \shortstack[c]{Swap\\T} &
    \shortstack[c]{Swap\\Blocks} &
    Avg. &
    \shortstack[c]{Put Back\\Opposite} &
    \shortstack[c]{Block Mat\\Branch} &
    \shortstack[c]{Rearrange\\Blocks Cycle} &
    \shortstack[c]{Swap T\\Restore} &
    Avg. \\
    \midrule
    DP3~\cite{dp3} & 5 & 14 & 51 & 9 & 9 & 17.6 & 0 & 0 & 12 & 1 & 3.3 \\
    CDP3~\cite{cdp3} & 1 & 35 & 83 & 15 & 13 & 29.4 & 0 & 0 & 31 & 3 & 8.5 \\
    Mem-0~\cite{rmbench} & 2 & 91 & 72 & 40 & 72 & 55.4 & 0 & 0 & 0 & 8 & 2.0 \\
    PAM~\cite{pam_state_ambiguity} & 4 & 67 & 81 & 42 & 17 & 42.2 & 10 & 36 & 67 & 0 & 28.3 \\
    MemoryVLA (Qwen-OFT)~\cite{memoryvla} & \textbf{6} & \textbf{100} & 64 & 80 & 0 & 50.0 & 0 & 0 & 1 & 0 & 0.3 \\
    VPWEM~\cite{vpwem} & 4 & 11 & 24 & 35 & 12 & 17.2 & 0 & 0 & 3 & 4 & 1.8 \\
    MemoryDP (Ours) & 3 & 59 & 98 & 97 & 38 & 59.0 & 20 & 47 & 39 & 21 & 31.8 \\
    \rowcolor{ourshl}
    MemoryDP3 (Ours) & 3 & \textbf{100} & \textbf{100} & \textbf{98} & \textbf{99} & \textbf{80.0} & \textbf{100} & \textbf{100} & \textbf{100} & \textbf{87} & \textbf{96.8} \\
    \midrule
    MemoryDP3(r) & -- & -- & -- & -- & -- & -- & 94 & 79 & 79 & 4 & 64.0 \\
    \bottomrule
    \end{tabular*}
\end{table*}
}

\newcommand{\tabAblationPlaceholder}{%
\begin{table}[t]
    \centering
    \caption{Memory component ablations (\%).}
    \label{tab:ablation_placeholder}
    \small
    \setlength{\tabcolsep}{3pt}
    \begin{tabular}{lcc}
    \toprule
    \textbf{Variant} & \shortstack[c]{SABench\\Avg.} & \shortstack[c]{RMBench~\cite{rmbench}\\Avg.} \\
    \midrule
    \rowcolor{ourshl}
    MemoryDP3 & \textbf{96.8} & \textbf{80.0} \\
    w/o anchor & 83.0 & \textbf{80.0} \\
    w/o working & 88.5 & 78.2 \\
    w/o episodic & 32.5 & 79.2 \\
    w/o anchor + episodic & 11.3 & 23.4 \\
    \bottomrule
    \end{tabular}
\end{table}
}

\newcommand{\tabSubsamplingGate}{%
\begin{table}[t]
    \centering
    \caption{Subsampling interval ablation on SABench (Infer.: action chunks per second).}
    \label{tab:subsampling_gate}
    \small
    \setlength{\tabcolsep}{3.0pt}
    \begin{tabular}{cccc}
    \toprule
    \textbf{Interval} & \shortstack[c]{SABench\\Avg.} & \shortstack[c]{Training\\time} & \shortstack[c]{Infer.\\(Hz)} \\
    \midrule
    1 & 96.0 & 1.9$\times$ & 16.1 \\
    \rowcolor{ourshl}
    \textbf{3} & \textbf{96.8} & 1$\times$ & 16.6 \\
    6 & 61.3 & 0.8$\times$ & 16.8 \\
    \bottomrule
    \end{tabular}
\end{table}
}

\newcommand{\tabPrefixCapacityAblation}{%
\begin{table}[t]
    \centering
    \caption{Action-prefix length $L$ and episodic capacity $K$. GFLOPs:
    dense inference compute per 8-action chunk.}
    \label{tab:prefix_capacity_ablation}
    \footnotesize
    \setlength{\tabcolsep}{2pt}
    \begin{minipage}[t]{0.48\columnwidth}
        \centering
        \begin{tabular}{cccc}
        \toprule
        $\boldsymbol{L}$ & \shortstack[c]{SABench\\Avg.} & \shortstack[c]{RMBench\\Avg.} & GFLOPs \\
        \midrule
        4  & 83.5 & 77.6 & 2.619 \\
        10 & 94.3 & 79.6 & 2.714 \\
        \rowcolor{ourshl}
        20 & \textbf{96.8} & 80.0 & 2.875 \\
        30 & 95.0 & \textbf{80.4} & 3.037 \\
        \bottomrule
        \end{tabular}
    \end{minipage}\hfill
    \begin{minipage}[t]{0.48\columnwidth}
        \centering
        \begin{tabular}{cccc}
        \toprule
        $\boldsymbol{K}$ & \shortstack[c]{SABench\\Avg.} & \shortstack[c]{RMBench\\Avg.} & GFLOPs \\
        \midrule
        10 & 93.8 & \textbf{80.2} & 2.874 \\
        \rowcolor{ourshl}
        20 & \textbf{96.8} & 80.0 & 2.875 \\
        30 & 79.0 & 79.8 & 2.876 \\
        40 & 86.8 & 80.0 & 2.876 \\
        \bottomrule
        \end{tabular}
    \end{minipage}
\end{table}
}

\newcommand{\tabComputeCost}{%
\begin{table}[t]
    \centering
    \caption{Inference and training cost on one RTX~4090 (inference: batch size
    1, 10 denoising steps, 8 actions per chunk, TF32; training: batch size 256).
    MiB/GiB: peak GPU memory.}
    \label{tab:compute_cost}
    \footnotesize
    \setlength{\tabcolsep}{2.5pt}
    \begin{tabular}{lrrrrrr}
    \toprule
     & & \multicolumn{3}{c}{Inference (per chunk)} & \multicolumn{2}{c}{Training (per step)} \\
    \cmidrule(lr){3-5}\cmidrule(lr){6-7}
    \textbf{Method} & Params & ms & GFLOPs & MiB & ms & GiB \\
    \midrule
    DP3~\cite{dp3} & 262.4\,M & 49.1 & 18.06 & 1090 & \textbf{106.5} & 9.1 \\
    CDP3~\cite{cdp3} & 14.0\,M & \textbf{44.4} & 3.73 & 243 & 276.0 & 27.9 \\
    \rowcolor{ourshl}
    MemoryDP3 (Ours) & 14.5\,M & 58.6 & \textbf{2.87} & \textbf{73} & 130.7 & \textbf{2.7} \\
    \bottomrule
    \end{tabular}
\end{table}
}

\newcommand{\tabRealWorldResults}{%
\begin{table}[t]
    \centering
    \caption{Real-world success rates (\%): mean over sequential subtasks
    (Piper) and full-task success (NERO).}
    \label{tab:realworld_results}
    \small
    \setlength{\tabcolsep}{3pt}
    \begin{tabular}{lccc}
    \toprule
    \textbf{Task} & \shortstack[c]{CDP\\\cite{cdp3}} & \shortstack[c]{PAM\\\cite{pam_state_ambiguity}} & MemoryDP (Ours) \\
    \midrule
    \multicolumn{4}{l}{\textit{AgileX Piper}} \\
    \emph{Sequential Button Tapping} & 76.3 & 78.8 & \textbf{88.8} \\
    \emph{Cup Location Recall}       & 57.5 & 75.0 & \textbf{87.5} \\
    Average                          & 66.9 & 76.9 & \textbf{88.2} \\
    \midrule
    \multicolumn{4}{l}{\textit{AgileX NERO}} \\
    \emph{Look and Press}            & 0    & 0    & \textbf{40} \\
    \emph{Shell Game}                & 35   & 60   & \textbf{85} \\
    \emph{Observe and Repeat}        & 40   & 65   & \textbf{90} \\
    Average                          & 25.0 & 41.7 & \textbf{71.7} \\
    \bottomrule
    \end{tabular}
\end{table}
}

\begin{document}

\maketitle

\begin{tikzpicture}[remember picture, overlay]
  \node[anchor=south, yshift=0.14in, align=center, text width=\textwidth,
        font=\fontsize{6.5}{7.8}\selectfont\color{black!75}]
    at (current page.south) {%
      \textcopyright~2026 IEEE. Personal use of this material is permitted.
      Permission from IEEE must be obtained for all other uses, in any current
      or future media, including reprinting/republishing this material for
      advertising or promotional purposes, creating new collective works, for
      resale or redistribution to servers or lists, or reuse of any copyrighted
      component of this work in other works.%
    };
\end{tikzpicture}

\begin{abstract}
Modern visuomotor policies have made rapid progress in robotic manipulation,
but typically rely on short-term observations and struggle to capture
non-Markovian dependencies. This limitation becomes critical in
state-ambiguous manipulation, where visually recurring observations appear at
different task phases and require different subsequent actions. We propose
MemoryDP, a memory-augmented causal diffusion policy that organizes
observation history into anchor, working, and episodic
memory stores and conditions causal action denoising jointly on retrieved
memory tokens and a historical-action prefix. To evaluate this disambiguation capability,
we further introduce 
SABench, a controlled simulation benchmark that evaluates history-based
disambiguation under recurring observations without relying on color, digit,
or language recognition. Experiments spanning simulation and real-world robotic tasks show that MemoryDP
outperforms representative
baselines, while detailed ablations quantify how individual memory stores and key
design choices affect performance, providing empirical insights for memory-aware visuomotor policy design. Project page: \mbox{\url{https://memorydp.github.io/}}.

\end{abstract}

\section{Introduction}

Recent visuomotor policies have made rapid progress in robotic
manipulation~\cite{diffusion_policy,pi06star,memoryvla,eventvla}. However, many policies still predict actions based solely on
short-term observations~\cite{dp3,rdt2}. This is effective when local geometry and
immediate feedback suffice to determine the next action, but it is far from
adequate for memory-dependent manipulation tasks.

A key challenge arises from state ambiguity: within a task,
visually recurring observations may appear at different phases, while requiring different
subsequent actions. As shown in Fig.~\ref{fig:state_ambiguity}(a),
when the robot encounters visually recurring observations above the button array at different task phases,
a policy conditioned on short-term observations cannot determine which button to press next.
This is not merely a conventional long-horizon execution problem---as long as all task-relevant information remains visible,
a long-horizon task can remain Markovian. Resolving state ambiguity instead requires the
robot to retrieve disambiguating evidence from the episode history.

Existing visuomotor policies incorporate history through several
mechanisms, used individually or in combination, with different trade-offs in
temporal coverage, information fidelity, and computational cost. An enlarged
finite history window~\cite{longdp,contextvla} but scales in cost and discards evidence once it exits the window. Recurrent states~\cite{remem_vla} or compressed memory
banks~\cite{memoryvla} extend temporal coverage at bounded cost, but their compact representations
may not preserve fine-grained observations or temporal structure. Selective keyframe storage
and retrieval~\cite{eventvla,himemwam} preserves selected evidence efficiently, but imperfect selection
may omit task-critical moments.

\figStateAmbiguity

Organizing memory through complementary temporal roles offers a promising
direction for reconciling these trade-offs. Cognitive research distinguishes working memory, a limited-capacity workspace
for temporary storage and ongoing processing, from longer-term memory that supports
retention beyond the immediate context, and indicates that event boundaries structure
memory encoding~\cite{atkinson1968,baddeley1974,zacks2007}. Inspired by this
organization, we propose MemoryDP, a memory-augmented causal diffusion policy
with three complementary memory stores (Fig.~\ref{fig:state_ambiguity}(b)):
anchor memory pins the episode reference state at task onset, working memory
keeps an uncompressed window of recent observation tokens, and a subsampling-gated
episodic memory continually distills observations overflowing the working
window into a fixed set of summary slots, maintaining evidence beyond the recent
window at constant cost. The framework supports both RGB and point-cloud
observation encoders; its point-cloud instantiation is denoted MemoryDP3. At
each inference step, the policy encodes the current observation into a query
token and uses it to retrieve memory tokens from all
three stores. It then conditions causal action denoising jointly on these
retrieved memory tokens and a rolling historical-action prefix, enabling
chunk-wise autoregressive generation from observation and action history.

Existing benchmarks for memory-dependent
manipulation~\cite{sam2act,rmbench,memoact,robomme,eventvla,robomemarena} are
not well suited to evaluating state-ambiguous manipulation: they often couple
memory evaluation with auxiliary perceptual requirements such as color, digit,
or language recognition, and, more fundamentally, lack an explicit task-level
criterion for identifying state-ambiguous tasks. We therefore propose Temporal
Disambiguation Complexity (TDC), which quantifies the number of times a
visually recurring observation appears across task phases while requiring
different subsequent actions. Guided by this criterion, we build SABench, a
State-Ambiguity Benchmark for Memory-Dependent Manipulation
(Fig.~\ref{fig:state_ambiguity}(c)) in the SAPIEN simulation
engine~\cite{sapien}, whose controlled tasks pair visually recurring
observations with phase-dependent actions while excluding the above auxiliary
requirements. Our main contributions are as follows:

\begin{itemize}
    \item We propose MemoryDP, a memory-augmented causal diffusion framework for
    state-ambiguous manipulation. A single causal denoiser conditions jointly
    on role-separated anchor, working, and episodic memory and on a rolling
    historical-action prefix, trained end-to-end in one stage without extra
    annotations.

    \item We introduce Temporal Disambiguation Complexity (TDC), an explicit task-level criterion for identifying and characterizing state-ambiguous manipulation tasks, and build SABench, a controlled simulation benchmark guided by TDC for evaluating history-based disambiguation while reducing confounding from auxiliary perception and trial-and-error shortcuts.

    \item We conduct experiments across simulation and real-world robotic tasks, demonstrating
    that MemoryDP outperforms representative baselines. We further perform detailed
    ablations of its memory design, characterizing the contributions of individual
    stores and the effects of key design choices, and providing empirical insights
    for memory-aware visuomotor policy design.
\end{itemize}

\section{Related Work}

\subsection{Memory-Augmented Policies for Manipulation}
Visuomotor policies typically condition on short-term observations, which may
be insufficient when decisions depend on earlier
episode evidence. History-aware policies use several mechanisms, individually
or in combination. Finite-history-window methods extend the input with finite
multi-frame, trajectory, or recoded representations
\cite{cronus_vla,longdp,tracevla,contextvla,pam_state_ambiguity}; their
temporal coverage remains bounded. Other methods propagate compact states or
query bounded memory banks \cite{remem_vla,tempofit,sam2act,memoryvla}.
These designs control context growth through recurrent propagation, finite
storage, consolidation, or eviction, creating method-specific trade-offs in
temporal coverage and information fidelity. Selective methods retain
keyframes or boundary states \cite{memer,eventvla,himemwam}; imperfect
selection may omit task-relevant evidence. Hybrid designs combine recent
context with compressed or role-specific longer-term stores
\cite{rmbench,mem,memoact,vpwem,memorywam}. Several memory policies rely on
subtask or keyframe labels or on multi-stage training
\cite{rmbench,memer,mem,eventvla,vpwem}, and CDP \cite{cdp3} conditions on
past actions with only a short window of recent observations. MemoryDP
organizes observation history into a fixed task-onset anchor, a recent working
window, and fixed-budget episodic summaries, and conditions causal action
denoising jointly on retrieved memory tokens and a rolling historical-action
prefix, trained end-to-end in a single stage without extra annotations.

\subsection{Benchmarks for Memory-Dependent Manipulation}
General-purpose manipulation benchmarks cover diverse manipulation tasks
\cite{rlbench,calvin,libero,robocasa}, but are not
designed specifically to evaluate memory dependence. Memory-centric
suites---MemoryBench \cite{sam2act}, RMBench \cite{rmbench}, MemoryRTBench
\cite{memoact}, RoboMME \cite{robomme}, RoboTwin-MeM \cite{eventvla}, and
RoboMemArena \cite{robomemarena}---more directly target memory demands.
Several of these suites include tasks requiring color, digit, or language
recognition \cite{rmbench,robomme,eventvla}, coupling memory evaluation with
auxiliary perceptual requirements. PAM \cite{pam_state_ambiguity} introduces
seven real-world state-ambiguity tasks, but provides neither a controlled
simulation suite nor an explicit task-level criterion. SABench addresses these
limitations through a controlled simulation suite in which TDC provides an
explicit criterion for state-ambiguous tasks; no task requires color, digit,
or language recognition, reducing auxiliary perceptual confounds and
broadening applicability across observation modalities.

\section{MemoryDP Framework}

\figMemoryDPOverview

\subsection{Overview of MemoryDP}

As illustrated in Fig.~\ref{fig:memorydp_overview}, MemoryDP is a causal
diffusion policy equipped with tri-level memory. The current visual observation
and proprioception are first encoded into a compact observation token $\query_t$,
which queries the anchor, working, and episodic memory stores. The causal
diffusion action head conditions target action-chunk denoising jointly on the
retrieved memory tokens, a diffusion-time token, and a rolling
historical-action prefix, enabling chunk-wise autoregressive inference.
After retrieval, $\query_t$ is written to memory for the next inference step.

\subsection{Tri-Level Memory and Retrieval}
\label{sec:method:memory}

At the observation-encoding stage, MemoryDP adopts a Diffusion Policy
(DP)-style image encoder~\cite{diffusion_policy}, whereas MemoryDP3 adopts a
DP3-style point-cloud encoder~\cite{dp3}. In both cases, the visual feature is
combined with proprioception to form the compact observation token
$\query_t=\enc(o_t,s_t)\in\R^D$, where $o_t$ is an RGB image (MemoryDP) or a
point cloud (MemoryDP3).

\figMemoryRetrievalTrace

\paragraph{Anchor memory}
Anchor memory stores the episode reference state at the task-onset boundary in
a single protected slot (Fig.~\ref{fig:memory_mechanism}(1a)). Since each
episode begins at task onset, the anchor is instantiated as the first encoded
observation, $\mem_t^{\mathrm{anc}}=\{\query_0\}$, and remains fixed throughout
the episode. For restoration-style tasks, it provides access to the initial
scene configuration after that observation has left the recent window.

\paragraph{Working memory}
Working memory stores recent encoded observation tokens in an uncompressed
first-in-first-out window. With window size $W{=}20$, the working memory before
frame $t$ is
\[
    \mem_t^{\mathrm{wm}}
    =(\query_{\max(0,t-W)},\ldots,\query_{t-1}).
\]
These tokens undergo no additional temporal compression and provide recent
observation transitions for representing local scene evolution and object-state
changes.

\paragraph{Episodic memory}
Episodic memory maintains a fixed-capacity bank of compressed summaries derived
from observations that have overflowed the working-memory window,
$\mem_t^{\mathrm{epi}}=(\ell_1,\ldots,\ell_k)$, where $k\le K$ and $K{=}20$.
It extends the represented time span beyond the recent window under a bounded
storage budget. Section~\ref{sec:method:episodic-update} describes its
subsampling, compression, and merging updates.

\paragraph{Memory retrieval}
Retrieval follows a read-before-write order: at inference step $t$, the policy
reads the pre-update state $\mem_t=(\mem_t^{\mathrm{anc}},\mem_t^{\mathrm{wm}},
\mem_t^{\mathrm{epi}})$, which contains only observations before $t$,
and writes $\query_t$ afterward to produce $\mem_{t+1}$. Thus, the current
feature guides retrieval and appears in the residual readout, but it is not
included among the memory keys and values read at the same step. It queries
each memory source independently. For
$m\in\{\mathrm{wm},\mathrm{anc},\mathrm{epi}\}$, the retriever computes
\[
    \retr_t^m =
    \query_t + \MHA\!\left(\LN(\query_t),\LN(\mem_t^m),\LN(\mem_t^m)\right).
\]
If a memory source is empty, the retriever returns the identity
readout $\retr_t^m=\query_t$. The three retrieved tokens are
kept as separate tokens and stacked into a conditioning sequence
$\cond_t^{\mathrm{mem}} =
[\retr_t^{\mathrm{wm}},\retr_t^{\mathrm{anc}},\retr_t^{\mathrm{epi}}]
\in\R^{3\times D}$,
and the diffusion-time token is appended for denoising step $\lambda$:
$\cond_{t,\lambda} =
[\cond_t^{\mathrm{mem}}, e_{\mathrm{time}}(\lambda)]$.

\subsection{Episodic Memory Update}
\label{sec:method:episodic-update}

When an observation token leaves the working-memory window, the episodic
update applies admission, compression, and bounded-bank maintenance in
sequence.

\paragraph{Subsampling gate} (Fig.~\ref{fig:memory_mechanism}(2a)). Because
consecutive observations are highly similar under high-frequency control, only
every $I$-th ($I{=}3$) overflow token is admitted, yielding a sparse stream
$u_1,u_2,\ldots$. This reduces near-duplicate entries while retaining temporal
coverage.

\paragraph{Causal compression} (Fig.~\ref{fig:memory_mechanism}(2b)). Every
$C{=}3$ admitted tokens are followed by a learned summary token and processed
by a causally masked transformer:
$\ell_j=\longenc(u_{(j-1)C+1},\ldots,u_{jC},s_{\mathrm{sum}})_{\mathrm{sum}}
\in\R^D$.

\paragraph{Adjacent merging} (Fig.~\ref{fig:memory_mechanism}(2c)). Each new
summary is appended to the episodic bank. When appending a summary would exceed
capacity $K$, the most similar adjacent pair is mean-merged,
$i^\star{=}\arg\max_i\Cos(\ell_i,\ell_{i+1}),\;
(\ell_i,\ell_{i+1})\!\mapsto\!\tfrac{1}{2}(\ell_i{+}\ell_{i+1})$, rather than
hard-dropping entries, retaining long-horizon evidence under a fixed budget.

\subsection{Memory-Conditioned Causal Diffusion}
\label{sec:method:diffusion}

Inspired by CDP~\cite{cdp3}, the causal diffusion action head takes as input a
visible action prefix followed by noisy target action tokens. The first $L{=}20$
positions are prefix positions; the remaining positions are prediction targets.
Temporal attention is causal at the chunk level: prefix tokens attend only
within their local chunk, while target tokens attend to the full prefix and to
the jointly denoised target chunk, without access to future executed actions or
observations.

\paragraph{Action prefix}
During training, the action prefix is filled from the demonstration action and
lightly perturbed with Gaussian noise (scale $1/6$), so the model learns to
condition on imperfect historical actions. At inference, the prefix is
initialized from a zero buffer perturbed by the same small noise and
progressively filled by previously denoised
predictions, forming a rolling action buffer.
The prefix supplies coarse-grained action-space temporal dynamics---what the
policy has recently predicted---through causal temporal attention, providing
motion continuity that may help disambiguate visually recurring observations.

\paragraph{Memory-conditioned denoising}
As shown in Fig.~\ref{fig:memorydp_overview}, each causal diffusion transformer
block first uses causal temporal attention to
propagate context from the action prefix into the noisy target tokens, then
applies cross-attention from the target tokens to the denoising-condition tokens
$\cond_{t,\lambda}$---the three retrieved memory tokens and the diffusion-time
token. Memory thus affects action generation through the same transformer block
that performs causal action denoising.
The denoiser predicts the clean action sample:
\[
    \hat{\traj}_t =
    \denoise(\tilde{\traj}_t,\cond_{t,\lambda}),
\]
where $\tilde{\traj}_t$ denotes the concatenated prefix and noisy-target
sequence; the prefix positions stay clamped throughout denoising and serve
only as visible context, while only the target positions are iteratively
denoised.

\subsection{Training}

\paragraph{Episode-sequential training}
Training follows the same read-before-write memory-update convention as
deployment.
The dataset streams frames in episode order---episode ordering is shuffled across
epochs, but frames within each episode are yielded sequentially to preserve the
causal structure required by memory updates. Within each streamed segment, the
working-memory window is gathered in parallel across frames and the anchor
readout is computed once per episode; only the episodic store advances frame by
frame, since retrieval at each inference step depends on the preceding memory
state. Memory is reset at
each episode start, and stored memory states are detached across training steps
to prevent cross-batch gradient flow.

\paragraph{Training objective}
The training loss is sample-prediction mean squared error on non-prefix
positions:
\[
    \loss_{\mathrm{diff}} =
    \E\left[
    \left\|(1-\mask)\odot(\hat{\traj}_t-\traj_t)\right\|_2^2
    \right],
\]
where $\mask$ marks prefix positions.

\section{SABench Benchmark}
\label{sec:sabench}

\subsection{Evaluation Principle}

SABench is designed to reduce confounding from auxiliary perception and search
shortcuts. Both confounds arise in existing memory benchmarks. In
RMBench~\cite{rmbench}, for example, \emph{battery try} and \emph{blocks
ranking try} allow multiple attempts within a single episode, so a memoryless
policy can score through trial and error rather than recall (DP3~\cite{dp3}
reaches 40\% and 70\%, respectively), while \emph{cover blocks}
and \emph{press button} hinge on color or digit recognition, coupling memory
evaluation with auxiliary perception demands and making comparisons sensitive
to observation modality. To avoid these confounds, each SABench task follows
two rules:
\begin{enumerate}
    \setlength{\itemsep}{0pt}
    \setlength{\parsep}{0pt}
    \setlength{\topsep}{2pt}
    \item \textbf{History-recoverable ambiguity.} The current observation is
    insufficient because visually recurring observations appear across phases yet require different
    subsequent actions; the missing information is recoverable from the episode history.
    \item \textbf{Broad policy applicability.} Success requires no color,
    digit, or language recognition and no open-ended trial-and-error, which
    keeps capability demands minimal so that the benchmark applies to more
    policies across different observation modalities.
\end{enumerate}
Under these constraints, success more directly reflects whether a policy can
retain and retrieve task-relevant memory.

\figSABenchTaskOverview

\subsection{Temporal Disambiguation Complexity and Evaluation Protocol}

\paragraph{TDC annotation}
SABench contains four state-ambiguous manipulation tasks.
Fig.~\ref{fig:sabench_task_overview} visualizes each task as a sequence of key
phases. Red boxes mark \emph{TDC points}: visually recurring observations that
require different subsequent actions across phases. Let $\mathcal{P}$ denote
the annotated key phases, $i\sim_o j$ indicate that phases $i$ and $j$ are
observationally equivalent, and $a_i$ the discrete subsequent action at
phase $i$. The TDC value is
\[
\mathrm{TDC}(\mathcal{T})
=\max\bigl(\{|\mathcal{C}|:\mathcal{C}\in\mathcal{S}\}\cup\{0\}\bigr),
\]
where $\mathcal{S}=\{\mathcal{C}\in\mathcal{P}/{\sim_o}:|\{a_i:i\in\mathcal{C}\}|\ge 2\}$,
i.e., the size of the largest recurring ambiguity set---the number of
red boxes: \emph{Block Mat Branch} has
four, \emph{Swap T Restore} three, \emph{Rearrange Blocks Cycle} two, and
\emph{Put Back Opposite} four.

\paragraph{Task descriptions}
Each task poses a distinct memory demand.
In \emph{Put Back Opposite}, a block moves center $\to$ original mat $\to$
opposite mat $\to$ original mat, so visually recurring single-block observations
appear four times and the policy must recall how many phases are done.
In \emph{Block Mat Branch}, the block visits the lower mat and the leftmost
empty mat in the upper row, returning to its original mat after each branch;
memory must track which branch is already completed.
In \emph{Rearrange Blocks Cycle}, two identical blocks rotate through three
locations, adding object identity ambiguity: history must be bound to the
correct block.
In \emph{Swap T Restore}, two identical T blocks are swapped and then
restored to their original poses; with no mats to snap to, memory must
retain each block's exact position and orientation.
Per-task step limits range from 959 to 1208.

\paragraph{Evaluation configurations}
SABench provides a \emph{clean} configuration with fixed initial layouts that
limits variation unrelated to the intended state ambiguity, and a \emph{randomized} configuration
that domain-randomizes clutter, lighting, textures, and height across training
and evaluation to stress-test memory retention under visual and physical
perturbation. SABench is built in the SAPIEN simulation engine~\cite{sapien},
reusing RMBench's~\cite{rmbench} simulation setup and data-generation pipeline,
with expert demonstrations produced under the same protocol.

\section{Experiments}

\subsection{Simulation Experimental Setup}
\label{sec:exp:sim-setup}

\paragraph{Benchmarks}
RMBench~\cite{rmbench} stratifies memory-dependent tasks by memory complexity.
We use its five-task $M(1)$ subset under the default settings, since several
tasks in the remaining subsets couple memory evaluation with the auxiliary
capabilities discussed in Section~\ref{sec:sabench}. SABench uses its clean
configuration for the main comparison.

\paragraph{Baselines}
We compare against
DP3~\cite{dp3} (3D diffusion, no memory),
CDP3~\cite{cdp3} (causal temporal context; the point-cloud variant of CDP~\cite{cdp3}),
Mem-0~\cite{rmbench} (memory-augmented VLA),
PAM~\cite{pam_state_ambiguity} (adaptive working memory),
MemoryVLA~\cite{memoryvla} (memory bank with token merging; its stronger
Qwen-OFT variant~\cite{eventvla}), and VPWEM~\cite{vpwem} (working and
episodic memory). MemoryDP uses a ResNet18~\cite{resnet} RGB encoder and
MemoryDP3 a DP3-style point-cloud encoder, with the same tri-level memory.

\tabCompletedFiveResults

\paragraph{Implementation and metrics}
All methods are trained single-task on 50 expert demonstrations and evaluated
over 100 rollout episodes, with step limits of $1.3\times$ the longest
demonstration per task. DP3, CDP3, MemoryDP, and MemoryDP3 are trained for
3000 epochs with batch size 256. DP3, CDP3, and MemoryDP3 use colorless point
clouds, and the other methods use RGB images. Mem-0, PAM, and MemoryVLA
additionally use language instructions, and PAM uses one global and two wrist
cameras instead of a single global camera. Mem-0 uses its official RMBench
$M(1)$ configuration without subtask decomposition, which needs no subtask
annotations. All remaining settings follow
each baseline's official configuration. Success rate is the fraction of
rollouts completing the full task.

\subsection{Evaluation on RMBench~\cite{rmbench} and SABench}
\label{sec:exp:sim-policy-eval}

\paragraph{Comparison with baselines}
MemoryDP3 achieves 80.0\% average success on RMBench and 96.8\% on SABench,
outperforming all baselines on both benchmarks (Table~\ref{tab:main_results}).
CDP3 improves over DP3 on RMBench (29.4\% vs.\ 17.6\%) through its
historical-action prefix, which maintains motion continuity across action
chunks, but both drop on SABench (8.5\% and 3.3\%), misordering actions by
repeating a phase-local action or reverting to an earlier phase's action. PAM
(42.2\% and 28.3\%) is limited by its finite working-memory window across
SABench's horizons of up to ${\sim}1200$ steps. MemoryVLA (Qwen-OFT) and Mem-0
are competitive on RMBench (50.0\% and 55.4\%) but reach only 0.3\% and 2.0\%
on SABench, and VPWEM 17.2\% and 1.8\%: success on single-memory tasks does
not transfer to repeated state ambiguity. Without
language instructions or VLM pretraining, MemoryDP is the strongest RGB policy
on both benchmarks (59.0\% and 31.8\%), suggesting that structured
observation-level memory can compensate for the representational advantages
of VLA architectures. All methods stay at or below 6\% on \emph{Observe And
Pick Up}, which requires fine-grained object identification and, as RMBench
notes, strong semantic understanding~\cite{rmbench}.

\paragraph{Memory versus observation modality}
MemoryDP3 and CDP3 share the point-cloud encoder, the causal denoiser, the
action prefix, and a 20-observation recent history; MemoryDP3 stores
observation tokens instead of re-encoding raw point clouds and adds anchor and
episodic memory. This raises success from 29.4\% to 80.0\% on RMBench and from
8.5\% to 96.8\% on SABench, while removing the two long-term stores lowers it
to 23.4\% and 11.3\% (Table~\ref{tab:ablation_placeholder}). With RGB input,
MemoryDP outperforms CDP on all five real-world tasks. The gap between MemoryDP and MemoryDP3
reflects the encoder, since stored tokens retain only what it represents: point
clouds capture metric positions and poses more reliably than an RGB encoder
trained from scratch (e.g., \emph{Put Back Opposite}: 20\% vs.\ 100\%).

\paragraph{Randomized configuration}
To test robustness to scene perturbations, we also evaluate MemoryDP3 under the
randomized SABench configuration (Section~\ref{sec:sabench}), reported as
MemoryDP3(r) in Table~\ref{tab:main_results}. It stays strong on \emph{Put Back
Opposite}, \emph{Block Mat Branch}, and \emph{Rearrange Blocks Cycle}
(94/79/79\%) but drops sharply on \emph{Swap T Restore} (4\%): cluttered scenes
inject distracting evidence into memory retrieval and action generation, and
randomly placed distractors interfere with the arm trajectory, amplifying the
pose precision needed to restore the T blocks.

\subsection{Memory Ablations and Analysis}
\label{sec:exp:memory-ablation}

\tabAblationPlaceholder

\paragraph{Memory components (Table~\ref{tab:ablation_placeholder})}
Episodic memory is the most critical component on SABench: removing it drops
the SABench average from 96.8\% to 32.5\%, while RMBench remains at 79.2\%,
confirming that SABench is more diagnostic of long-range state ambiguity than
RMBench. Removing both anchor and episodic memory further reduces SABench to
11.3\% and RMBench to 23.4\%, so the two long-term stores are complementary
rather than redundant. Anchor memory is critical for precision-sensitive phase
recovery (\emph{Swap T Restore}: 87\% to 40\% without it). Removing working
memory lowers SABench to 88.5\% and RMBench to 78.2\%, as the uncompressed
recent window supplies local transitions.

\tabSubsamplingGate

\paragraph{Subsampling interval (Table~\ref{tab:subsampling_gate})}
Training time is relative to interval~3 ($\approx$17\,h on a representative
task). Interval~3 matches interval~1 (96.8\% vs.\ 96.0\%) at nearly half the
training cost ($1\times$ vs.\ $1.9\times$) and with higher inference throughput
(16.6 vs.\ 16.1~Hz), while interval~6 trains faster ($0.8\times$) but drops to
61.3\%, skipping disambiguating transitions.

\tabPrefixCapacityAblation

\paragraph{Action-prefix length and episodic capacity (Table~\ref{tab:prefix_capacity_ablation})}
$L{=}20$ and $K{=}20$ perform best when averaged across the two benchmarks.
Shortening the prefix to $L{=}4$ drops SABench from 96.8\% to 83.5\%,
indicating a benefit from longer action context. Larger banks ($K{=}30/40$:
79.0/86.8\% on SABench) bring no gain, while $K{=}10$ remains competitive
(93.8\%).

\paragraph{What the memory encodes}
We test whether the policy acts on stored content by exchanging memory between
episodes on frozen MemoryDP3 checkpoints. In \emph{Put Back Block}, a block
must be returned to its initial mat among four identical, empty mats. At this
decision point, we replace one store with that of an episode whose block
started on another mat, keeping the current observation, action prefix,
weights, and diffusion noise fixed. Swapping the episodic store sends the
block to the other episode's mat in 20/20 unseen episodes, whereas swapping the
anchor or working store never does; episodic swaps likewise redirect 12/12
episodes on \emph{Block Mat Branch} and \emph{Put Back Opposite}. Linear probes
decode the initial mat at 100\% from the episodic bank versus 49.9\% from the
current observation (chance 25\%), and anchor tokens cluster perfectly by
initial layout.

\tabComputeCost

\paragraph{Computational cost (Table~\ref{tab:compute_cost})}
MemoryDP3 uses the fewest FLOPs and the least GPU memory in both inference and
training, and runs at 58.6\,ms per 8-action chunk. Memory, read once per chunk,
adds 0.2\% of the FLOPs and 2.6\,ms, constant in episode length and linear in
$K$ (Table~\ref{tab:prefix_capacity_ablation}). Encoding one point cloud per
training sample instead of CDP3's 20 halves the training step time
(0.47$\times$).

\subsection{Real-World Experiments}
\label{sec:exp:real-world}

\tabRealWorldResults

\begin{figure}[t]
    \centering
    \includegraphics[width=\columnwidth]{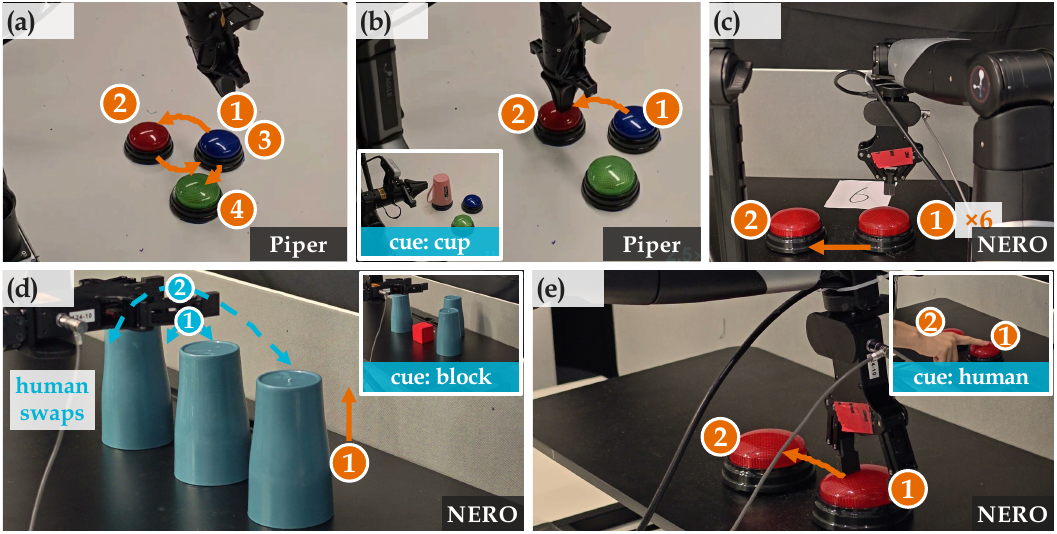}
    \caption{Real-world tasks: (a) \emph{Sequential Button Tapping} and
    (b) \emph{Cup Location Recall} on AgileX Piper; (c) \emph{Look and Press},
    (d) \emph{Shell Game}, and (e) \emph{Observe and Repeat} on AgileX NERO.
    Numbers give the action order; insets show cues that are no longer
    visible when the robot acts.}
    \label{fig:real_tasks}
\end{figure}

\paragraph{Setup and tasks}
We evaluate five memory-dependent tasks on two platforms
(Fig.~\ref{fig:real_tasks}). To reduce input-modality confounding, all
policies use $320{\times}240$ RGB images from a fixed global camera and a wrist
camera. For each task, we collect 50 teleoperated demonstrations at 30\,Hz and
compare against CDP---the image variant of the same causal diffusion
method~\cite{cdp3}---and PAM~\cite{pam_state_ambiguity} over 20 trials. An
AgileX Piper arm with a parallel-jaw gripper and RealSense D435i
cameras performs \emph{Sequential Button Tapping} (adapted from
PAM~\cite{pam_state_ambiguity}; tap blue$\to$red$\to$blue$\to$green) and
\emph{Cup Location Recall} (a cup placed on the red or green button is removed;
tap blue, then the covered button). An AgileX NERO arm with an Inspire
EG2-4C2 gripper and RealSense D405 cameras performs \emph{Look and Press}
(press the right button as many times as the digit on a card, then the left
button), \emph{Shell Game} (lift the cup hiding a block after a human swaps the
cups), and \emph{Observe and Repeat} (press the left and right buttons in the
order a human has just demonstrated).

\paragraph{Results}
MemoryDP outperforms both baselines on all five tasks
(Table~\ref{tab:realworld_results}). CDP achieves a reasonable rate on
\emph{Sequential Button Tapping}, where the fixed order is partially
recoverable from previously generated actions, but degenerates to random
guessing on \emph{Cup Location Recall}, whose cue lies outside its action history
and short observation window. The NERO tasks likewise depend on
evidence absent from the robot's own actions or accumulated over
identical-looking states; on \emph{Look and Press}, CDP and PAM keep pressing
the right button and never finish, whereas MemoryDP succeeds in 40\% of
trials; counting remains its hardest case.

\paragraph{Empirical insights for memory-aware design}
First, structure memory by temporal role: the anchor and episodic stores
drive long-horizon disambiguation, while the recent window supplies local
transitions (Tables~\ref{tab:main_results} and~\ref{tab:ablation_placeholder}).
Second, consolidate redundant episodic entries rather than enlarging the bank
(Table~\ref{tab:prefix_capacity_ablation}). Third, action history and a short
observation window complement but cannot replace long-term memory (Table~\ref{tab:realworld_results}).
Fourth, moderate subsampling of near-duplicate frames reduces training cost
without sacrificing accuracy (Table~\ref{tab:subsampling_gate}). Finally,
memory benefits from an encoder capturing task-relevant geometry.

\section{Conclusion}

In this work, we propose MemoryDP, a memory-augmented causal diffusion policy
that integrates anchor, working, and episodic memory with a
rolling action prefix for state-ambiguous manipulation. By
conditioning action denoising jointly on observation and action history, the design
supports history-based disambiguation of visually recurring observations without
relying on a separate high-level planner or VLA-scale pretraining. We further introduce TDC
and SABench for controlled evaluation of history-based disambiguation.
Experiments spanning simulation and real-world robotic tasks show that MemoryDP
outperforms representative baselines. Moreover, the tri-level memory design is
modular and largely agnostic to the underlying policy backbone; we hope it
provides empirical insights for exploring memory mechanisms in larger-scale
architectures such as vision-language-action and world action models.

\bibliographystyle{IEEEtranBST/IEEEtran}
\bibliography{IEEEtranBST/IEEEabrv,references}

\end{document}